\documentclass{article}
\usepackage{spconf,amsmath,graphicx}
\usepackage{amssymb,amsfonts}
\usepackage{algorithmic}
\usepackage{multirow}
\usepackage{adjustbox}
\usepackage{comment}
\usepackage{booktabs}
\usepackage{subcaption}

\title{Interpretable generative graph attention for representation learning and reconstruction of multimodal neuroimaging data}
\name{Meenu Ajith$^{*1}$, Ishaan Batta$^{*2+}$, Vince Calhoun$^1$
\thanks{* indicates shared first author with equal contributions. \\
 $+$ Corresponding author: Ishaan Batta (ishaan@mfs.iitr.ac.in)}}
\address{
    \small1. Tri-institutional Center for Translational Research in Neuroimaging and Data Science (TReNDS): \\ \small Georgia State University, Georgia Institute of Technology, and Emory University, Atlanta, USA \\ 
    \small 2. Indian Institute of Technology (IIT) Roorkee, Roorkee, India
}

\begin{document}
%
\maketitle

\begin{abstract}
Deep generative architectures offer a means of learning low-dimensional representations for reconstruction and prediction from multimodal neuroimaging data. Here, we study how condition-specific information from structural and functional brain features is represented across a reconstruction architecture and visualized biologically. We develop a multimodal GATv2 framework using structural gray matter volumes and static functional network connectivity graphs. The framework systematically analyzes how condition-specific group differences and predictability evolve from input embeddings through latent representations to attention maps. To enhance interpretability, representations are aggregated across functional brain subdomains, linking model behavior to higher-order brain network interactions. Using biological sex as the target condition in a large neuroimaging cohort, the framework achieves robust multimodal reconstruction and strong sex discriminability. Overall, this work highlights the potential of deep generative architectures as interpretable tools for characterizing the effects of biological and clinical variables through relevant brain representations.

\end{abstract}
\vspace{-6pt}
\vspace{-9pt}
\section{Introduction}
\vspace{-6pt}
\label{sec:intro}
Machine learning methods for magnetic resonance imaging (MRI) have been used to study how brain structure and function relate to demographic and clinical variables \cite{nenning2022machine, davatzikos2019machine}. Apart from supervised prediction \cite{nenning2022machine}, frameworks based on unsupervised and semi-supervised learning help create low-dimensional representations from high-dimensional MRI data \cite{du2020neuromark, mwangi2014review}. Deep learning and generative models provide robust approaches for learning such representations into a latent space for prediction \cite{avbervsek2022deep} as well as reconstruction or generation tasks \cite{gong2023generative}. Latent and reconstruction spaces of these models can help extract meaningful associative patterns upon conditional training with assessment variables \cite{asperti2023comparing}.
\vspace{-2pt}

Multimodal models combining structural and functional MRI (sMRI and fMRI) provide a more comprehensive view than unimodal analyses \cite{calhoun2016multimodal}. This is achieved by using voxel-level feature maps \cite{avbervsek2022deep, gong2023generative} or features summarized at the level of brain regions and components, such as gray matter volume (GMV) vectors or static functional network connectivity (sFNC) \cite{du2020neuromark}. Graph neural network (GNN) based encoders offer a potentially effective way to represent multimodal features involving sFNC and GMV vectors \cite{bessadok2022graph}. However, it is important to study how information is represented in GNN-based encoders in terms of brain components and functional networks. In particular, it is important to understand how condition-specific patterns get encoded during training and if they can be interpreted in a biologically relevant manner. 
\vspace{-2pt}

We introduce a multimodal graph variational autoencoder framework based on the graph attention network (GATv2) for encoding, conditional reconstruction, and downstream representation of sMRI and sFNC features. By defining graphs using GMV and sFNC features as node and edge attributes, respectively, we train the reconstruction model on a large neuroimaging dataset  ($N > 10,000$) with biological sex as the conditional variable. We analyze how sex-specific predictive and group difference patterns are represented in the GATv2 embeddings and attention maps. This fusion of GMV and sFNC features into a graph allows these intermediate representations to be interpreted in terms of biologically meaningful brain components and networks. With rigorous experiments across modality and conditioning paradigms, we demonstrate that our framework achieves consistent reconstruction performance while providing insights into how condition-specific discriminability across multiple brain subdomains is represented in the trained architecture.

\vspace{-9pt}
\section{Materials and Methods}
\vspace{-6pt}
\subsection{Dataset and Preprocessing}
\vspace{-6pt}
Neuroimaging data of 10,000 (5376 M/4624 F) participants from the UK Biobank cohort were used in this study. The resting-state fMRI (rs-fMRI) data were pre-processed using a fully automated NeuroMark pipeline \cite{du2020neuromark} to derive subject-level spatial maps and associated time courses (TCs) for 53 brain components. A 53x53 Static functional network connectivity (sFNC) matrix based on pair-wise Pearson correlations among the 53 TCs was computed for every subject. The 53 brain components were divided into seven functional subdomains: Subcortical (SC), Auditory (AUD), Sensorimotor (SM), Visual (VIS), Cognitive Control (CC), Default Mode Network (DMN), and Cerebellar (CB).  Mean GMV values extracted from the structural masks for the 53 components formed the structural features.
\vspace{-12pt}
\subsection{Graph Attention-based Variational Modeling}
\vspace{-6pt}
We propose a graph-based variational framework to jointly model functional and structural neuroimaging data. Let $(\mathbf{X}^{f} \in \mathbb{R}^{53 \times 53}, \mathbf{X}^{s} \in \mathbb{R}^{53})$ denote the functional and structural data corresponding to sFNC matrix and GMV vector for a given subject, respectively. The sFNC matrix, as the adjacency matrix for the weighted brain graph $\mathcal{G} = (\mathcal{V}, \mathcal{E})$ with nodes $v_i \in \mathcal{V}$ as brain components and edges $e_{ij} \in \mathcal{E}$ as connectivity strength, was fused with the component-wise structural GMV values as node-level features, thus yielding a fused node feature matrix $\mathbf{H}_0 \in \mathbb{R}^{53\times54} $ through early fusion. $\mathbf{H}_0$ is then encoded using a multi-layer graph attention network based on the GATv2 formulation to dynamically weigh the influence of its neighbors on a node, capturing higher-order dependencies in functional brain networks. The GATv2 layer updates the representation for a node $i$ as follows:
\vspace{-6pt}
\begin{equation}
    \mathbf{h}_i^{(l+1)} =
\sigma
\left(
\sum_{j \in \mathcal{N}(i)}
\alpha_{ij}^{(l)}
\mathbf{W}^{(l)} \mathbf{h}_j^{(l)}
\right)
\end{equation}
\vspace{-6pt}

where $\mathbf{h}_i^{(l)}$ indicates the feature vector of node $i$ at layer $l$, $\mathbf{W}^{(l)}$ is a learnable transformation matrix and $\alpha_{ij}^{(l)}$ are the attention coefficients.
\vspace{-4pt}
\begin{equation}
    \alpha_{ij}^{(l)} =
\text{softmax}_j
\left(
a
\left(
\mathbf{W}^{(l)}\mathbf{h}_i^{(l)},
\mathbf{W}^{(l)}\mathbf{h}_j^{(l)}
\right)
\right)
\end{equation}
\vspace{-14pt}

where $a(\cdot)$ is a learnable attention function. This mechanism helps the encoder to selectively highlight the most significant connection for each brain region. Graph attention captures relational dependencies, while a learnable region embedding matrix, $\mathbf{M} \in \mathbb{R}^{53\times d}$ is introduced to encode component-specific characteristics, where $d$ denotes the embedding dimension. The region embedding $\mathbf{m}_{i} \in \mathbb{R}^{d}$ corresponding to the brain component $i$ is concatenated with its graph-encoded representation $\mathbf{h}_{i}$, resulting in a region-conditioned feature vector.
\vspace{-6pt}
\begin{equation}
    \tilde{\mathbf{h}}_i = [\mathbf{h}_i \, \| \, \mathbf{e}_i] \in \mathbb{R}^{2d}
\end{equation}
\vspace{-16pt}

Unlike standard VAEs that encode each sample into a single global latent vector, the proposed model employs a node-level variational framework. The encoder predicts the parameters of a Gaussian latent variable for each brain region $i$ as follows:
\vspace{-6pt}
\begin{equation}
    q_{\phi}(z_i | \mathbf{X}^{f}, \mathbf{X}^{s})=
\mathcal{N}(\mu_i, \sigma_i^2)
\end{equation}
\vspace{-12pt}

\begin{figure}[h!]
    \centering
    \vspace{-8pt}
\includegraphics[width=\linewidth]{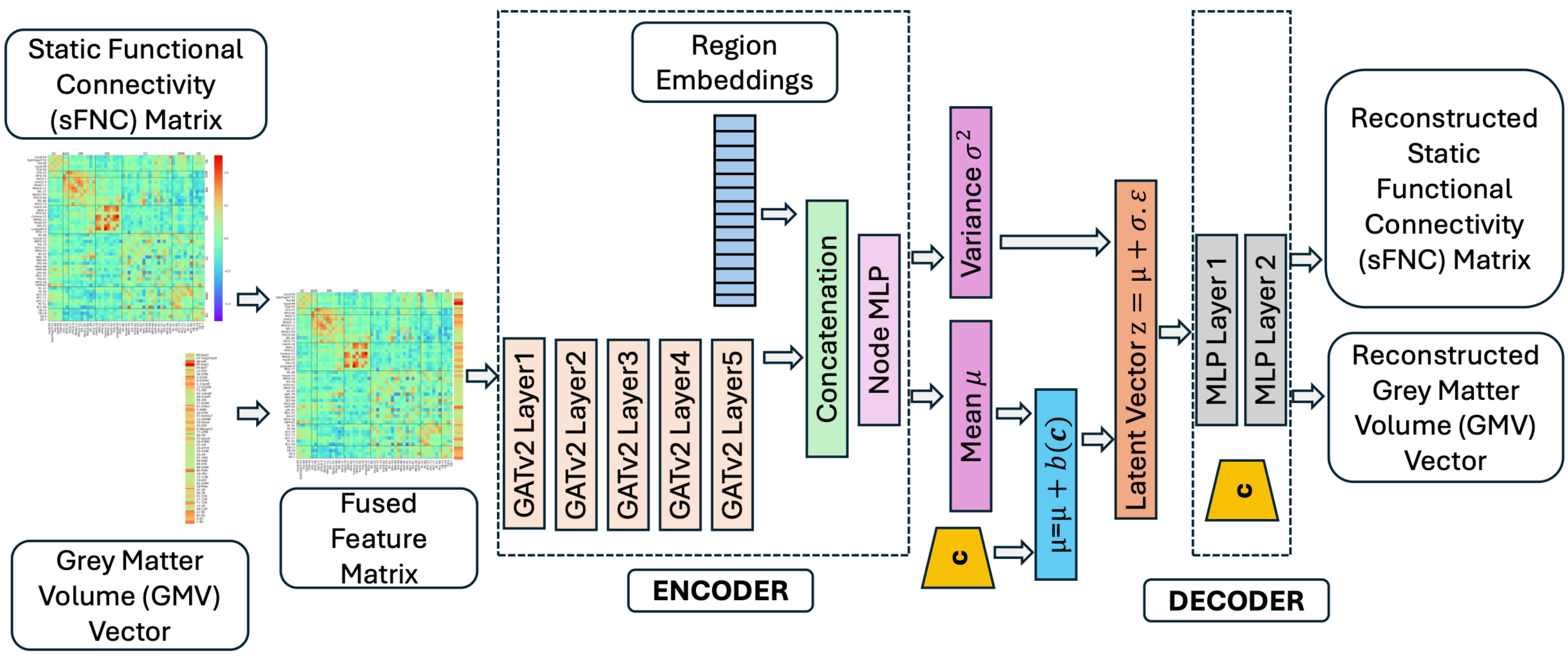}
    \vspace{-16pt}
    \caption{\small Architecture of the proposed multimodal fusion VAE framework. The sFNC matrix from fMRI and the GMV vector from sMRI are concatenated as node features (early fusion) and encoded using a GATv2 graph encoder conditioned on regional embeddings. Additionally, an MLP decoder reconstructs both modalities jointly.}
    \vspace{-8pt}
    \label{fig:main}
\end{figure}

The concatenated vector $\tilde{\mathbf{h}}_i$ is passed through a shared node-wise Multi Layer Perceptron (MLP), which is applied across all regions, to estimate the variational parameters such as mean $\mu_i$ and variance $\log\sigma_i^2 $ of the posterior distribution $q_{\phi}(z_i | \mathbf{X}^{f}, \mathbf{X}^{s})$.
The node-level latent variables are concatenated to form a subject-level latent vector $\mathbf{z}$, and sampling is performed using the reparameterization trick. The overall architecture of the proposed method is shown in Fig.~\ref{fig:main}.

In the conditional model, subject-level metadata is incorporated into the latent inference and generation process. During the encoder stage, the latent mean is modulated using the conditioning variable $\mathbf{c}$ as $\mu_i = \mu_i + b(c)$, where $b(c)$ is a learned embedding derived from the conditioning variable. This addition process shifts the latent distribution and helps to highlight subject-specific conditional characteristics. In the decoder, the conditioning variable is projected into a low-dimensional vector and concatenated with the latent vector $\tilde{\mathbf{z}} = [\mathbf{z}, g(c)]$, where $g(\cdot)$ is a learned projection vector. This strategy helps the model to perform metadata-specific controlled generation while preserving a compact latent space representation. Finally, the proposed model is trained by maximizing the evidence lower bound (ELBO).
\vspace{-6pt}
\begin{equation}
    \mathcal{L}_{VAE} =
\mathbb{E}_{q_\phi(\mathbf{z})}
\left[
\log p_\theta(\mathbf{X}|\mathbf{z},c)
\right]
\beta
D_{KL}(q_\phi(\mathbf{z}) || p(\mathbf{z}))
\end{equation}
\vspace{-14pt}

where $p(\mathbf{z})$ is a standard Gaussian prior and $\beta$ balances the reconstruction fidelity and latent regularization.

\begin{figure*}[htbp]
    \centering
    \vspace{-14pt}
    \tiny
    \setlength{\tabcolsep}{0pt}
    \renewcommand{\arraystretch}{0}
    \begin{tabular}{ccccccc}
        \includegraphics[width=0.14\textwidth]{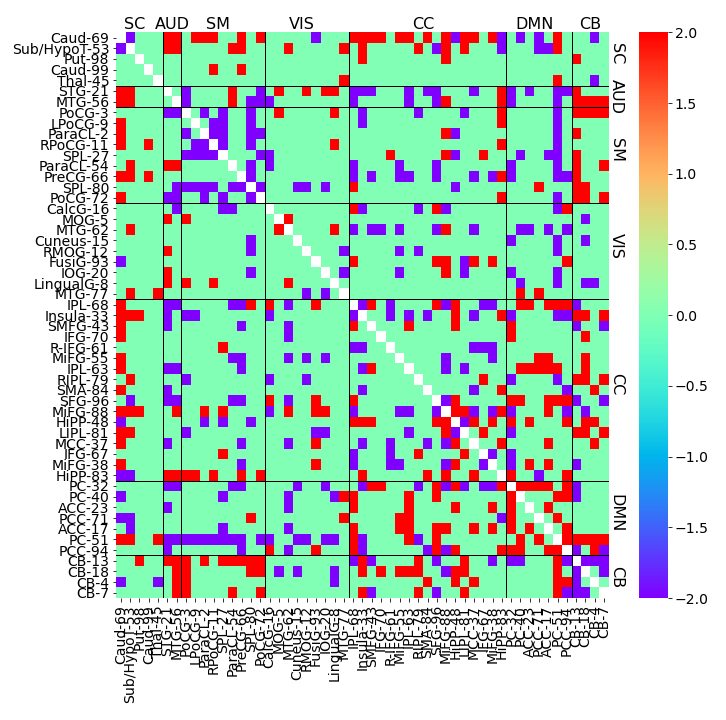} &
        \includegraphics[width=0.14\textwidth]{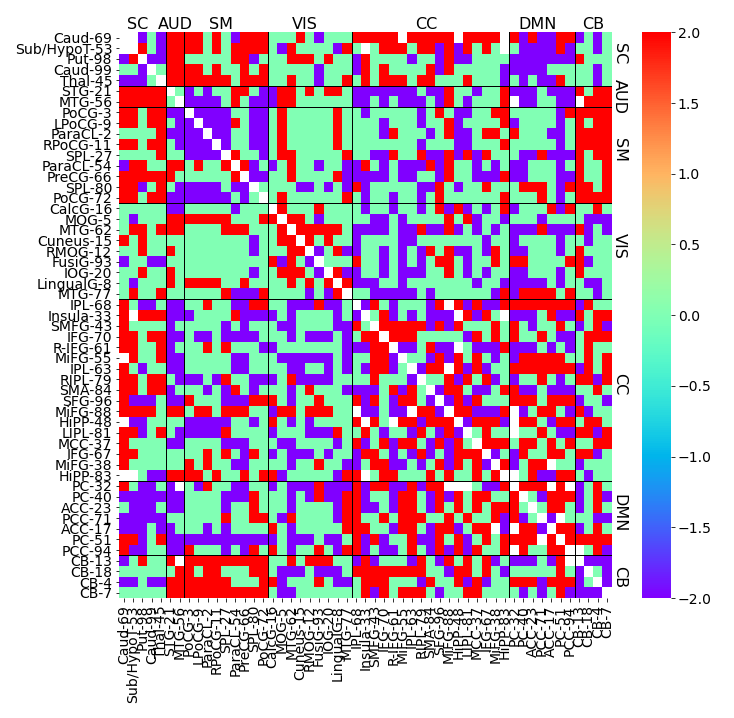} &
        \includegraphics[width=0.14\textwidth]{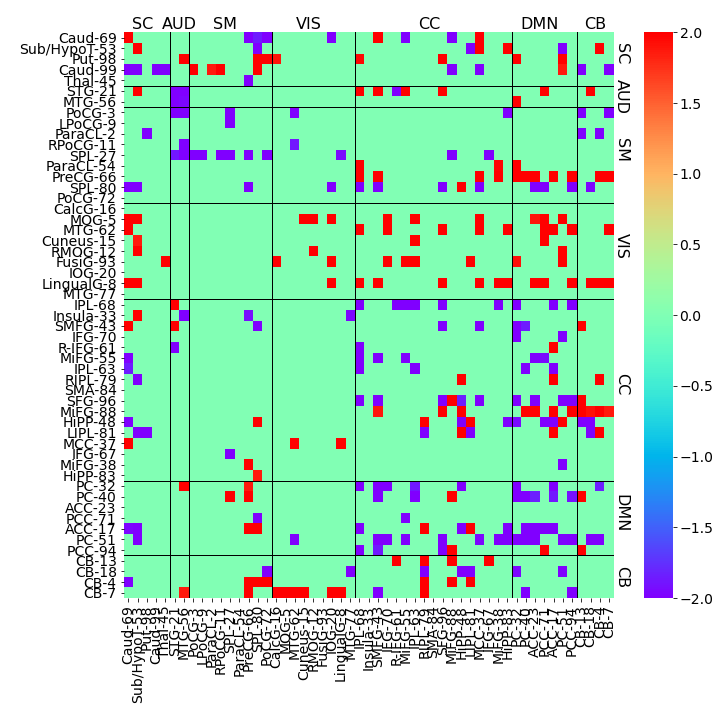} &
        \includegraphics[width=0.14\textwidth]{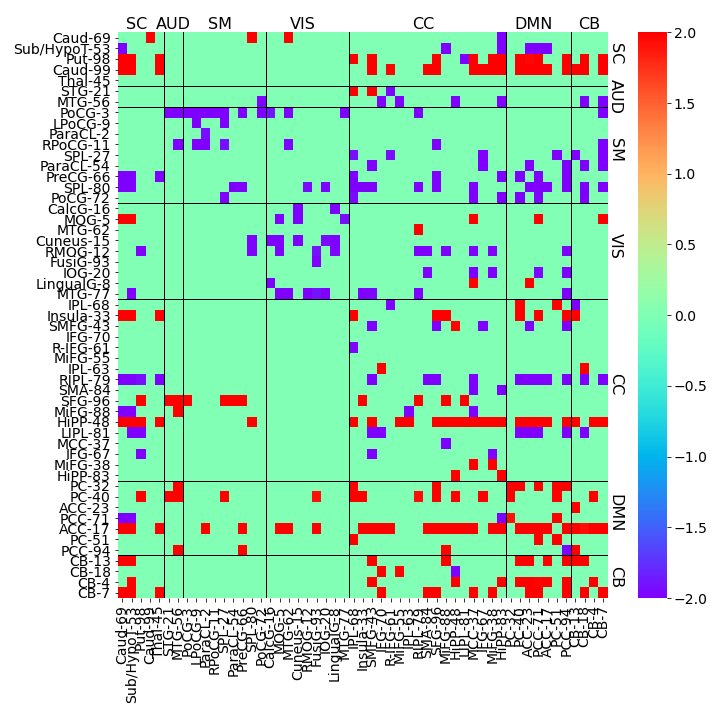} &
        \includegraphics[width=0.14\textwidth]{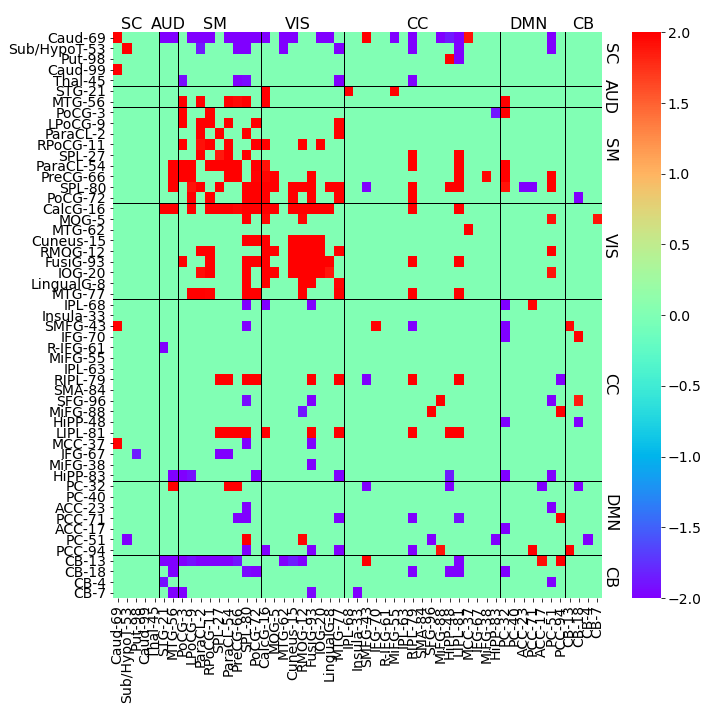} &
        \includegraphics[width=0.14\textwidth]{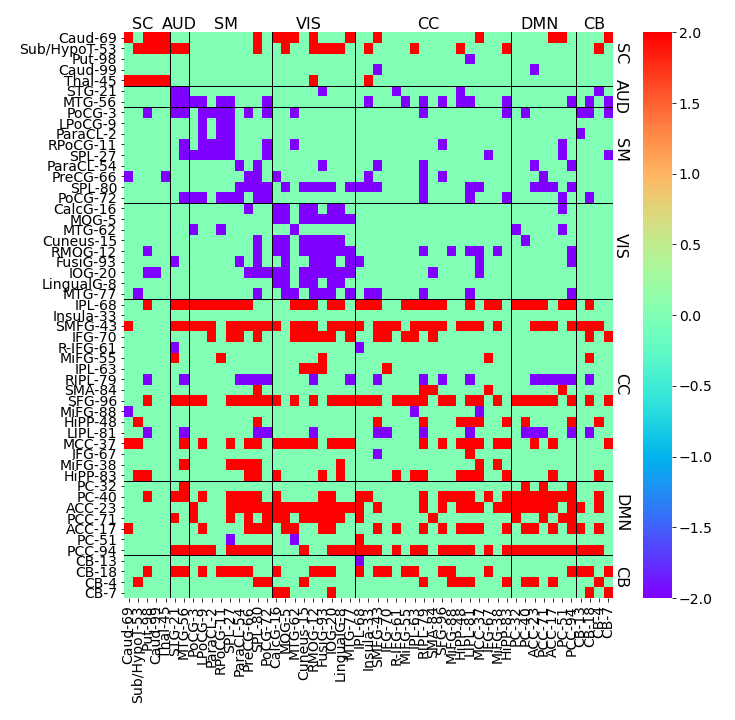} &
        \includegraphics[width=0.14\textwidth]{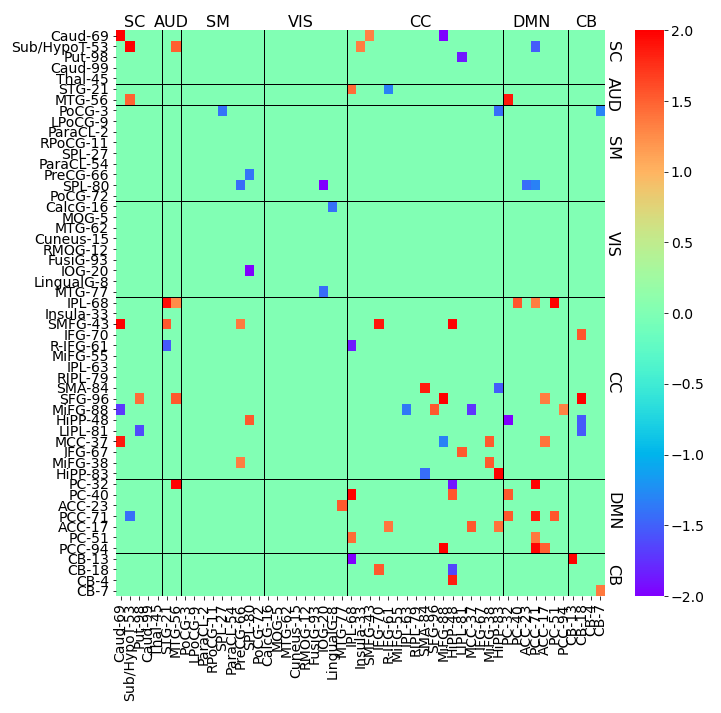} \\
        (a) True data & (b) Reconstructed data & (c) Attention (layer 1) & (d) Attention (layer 2) & (e) Attention (layer 3) & (f) Attention (layer 4) & (g) Attention (layer 5) \\
    \end{tabular}
    \vspace{-8pt}
    \caption{\small Group differences in true data, reconstructed data, and attention maps from encoder layers. Group difference maps are computed as $ -sign(t).log(p)$ from a two-sample t-test, retaining only entries that survive false discovery rate (FDR) correction.}
    \vspace{-14pt}
    \label{fig:group_differences}
\end{figure*}
\vspace{-9pt}
\section{Experiments and Results}
\vspace{-6pt}
Both unimodal and multimodal architectures of the multimodal graph-based VAE were evaluated in conditioned and unconditioned settings. In the conditional case, biological sex was used as a conditioning signal. In the multimodal case, the sMRI vector was concatenated to the fMRI matrix along the feature dimension, forming a fused $53\times54$ representation. The VAE encoder used a 5-layer GATv2 backbone with 256 hidden dimensions. Its output was concatenated with learned 256-dimensional region embeddings and passed through a node-level MLP, yielding a 53-dimensional latent space.  The decoder was a 2-layer MLP with 256 hidden dimensions. The model was trained using the AdamW optimizer with a learning rate of $2 \times 10^{-4} $ and weight decay of $1 \times 10^{-5} $ for 100 epochs, with a KL weighting factor of  $\beta=0.3$. Data were split as 80\% training, 10\% validation, and 10\% testing sets, with model selection based on the best validation loss. 
\vspace{-9pt}
\subsection{Reconstruction Metrics Across Model Conditions}
\vspace{-6pt}
Table.~\ref{tab:results} summarizes the reconstruction performance of the multimodal graph VAE across all settings. The fMRI reconstruction achieves consistently strong correlations with low MSE, indicating that the functional connectivity structure is well-preserved by the learned latent representations. Unimodal models slightly outperform their multimodal counterparts on fMRI reconstruction. This indicates that incorporating sMRI as an additional reconstruction target introduces a competing objective that marginally diminishes fMRI-specific reconstruction quality. The effect of sex conditioning on fMRI reconstruction is negligible, indicating that conditioning does not substantially alter the model's ability to reconstruct functional connectivity patterns. 
\begin{table}[h!]
\centering
\vspace{-6pt}
\caption{\small Reconstruction performance across modalities and models}
\vspace{-6pt}
\begin{adjustbox}{max width=\columnwidth}
\label{tab:results}
\begin{tabular}{|l|l|c|c|c|}
\hline
\textbf{Modality} & \textbf{Conditioning} & \textbf{MSE} & \textbf{Frobenius} & \textbf{Correlation} \\
\hline
\multirow{4}{*}{fMRI} 
  & Unimodal unconditional   & $0.03 \pm 0.01$ & $9.46 \pm 1.16$ & $0.84 \pm 0.05$ \\
  & Multimodal unconditional & $0.04 \pm 0.01$ & $9.93 \pm 1.25$ & $0.82 \pm 0.05$ \\
  & Unimodal conditional      & $0.03 \pm 0.01$ & $9.53 \pm 1.18$ & $0.83 \pm 0.05$ \\
  & Multimodal conditional    & $0.04 \pm 0.01$ & $10.06 \pm 1.29$ & $0.81 \pm 0.06$ \\
\hline
\multirow{4}{*}{sMRI} 
  & Unimodal unconditional   & $0.36 \pm 0.89$ & $4.06 \pm 1.63$ & $0.99 \pm 0.01$ \\
  & Multimodal unconditional & $0.26 \pm 0.26$ & $3.59 \pm 1.06$ & $0.99 \pm 0.01$ \\
  & Unimodal conditional      & $0.26 \pm 0.63$ &  $3.44 \pm 1.40$& $0.99 \pm 0.01$ \\
  & Multimodal conditional    & $0.29 \pm 0.29$ & $3.72 \pm 1.17$ & $0.99 \pm 0.01$ \\
\hline
\end{tabular}
\end{adjustbox}
\vspace{-6pt}
\end{table}

sMRI reconstruction achieves near-perfect correlations of 0.99 across all four settings with minimal variance, indicating that the 53-dimensional morphological feature vector is highly reconstructable regardless of conditioning or fusion strategy. The unimodal unconditional sMRI exhibits the highest MSE with high standard deviation. Both multimodal and conditional configurations reduce this variance. The multimodal unconditional (MSE $0.26 \pm 0.26$) and unimodal conditional ($0.26 \pm 0.63$) settings achieve the lowest mean reconstruction error, while the multimodal conditional models show the most stable error distribution overall ($0.29 \pm 0.29$). Thus, multimodal fusion and sex conditioning improve the stability of sMRI reconstruction. The same patterns is present in Frobenius norms, where the unimodal conditional configuration has the lowest value. Thus, conditioning contributes more to absolute sMRI error reduction than fusion alone.
\vspace{-12pt}
\subsection{Interpretability and Group-Level Analysis}
\vspace{-6pt}
Fig.~\ref{fig:group_differences} presents the sex-based group difference maps for true and reconstructed data, and attention weights across the five encoder layers. Negative values indicate stronger connectivity in females, whereas positive values indicate the reverse. In the true sFNC data, sex differences are most pronounced in the sensorimotor (SM) subdomain, with strong negative values, while other functional domains show mixed patterns. The reconstructed data largely preserves the dominant SM pattern observed in the true data, confirming that the model successfully captures the main sex-discriminative connectivity structure. Additional differences emerge in other regions, potentially reflecting subtle covariance patterns propagated through the sex-conditioned latent representations and decoder.

In Fig.~\ref{fig:group_differences}(c)-(g), attention weights are obtained by averaging multi-head GATv2 attention coefficients across heads, yielding a symmetric $53 \times 53$ attention matrix per subject and layer, reflecting relative importance of neighboring brain regions during encoding. In layer 1, prominent negative group differences are present in the AUD and DMN subdomains. This aligns with prior findings \cite{zhang2025sex, ritchie2018sex} showing stronger connectivity in females than males. In layer 2, negative group differences emerge in SM domain, while VIS shifts from positive to negative, and the DMN reverses to positive, indicating a progressive refinement of sex-specific connectivity patterns \cite{weis2019sex}. Layer 3 reveals prominent positive group differences in the SM and VIS subdomains, which reverse to negative differences in layer 4, extending into the AUD domain. These transitions indicate that successive encoder layers capture complementary sex-specific connectivity patterns. By layer 5, the attention differences become sparse, indicating saturation in the extraction of meaningful sex-discriminative information. 
\begin{figure}[t]
    \centering
    \begin{tabular}{cc}
        \includegraphics[width=0.23\textwidth]{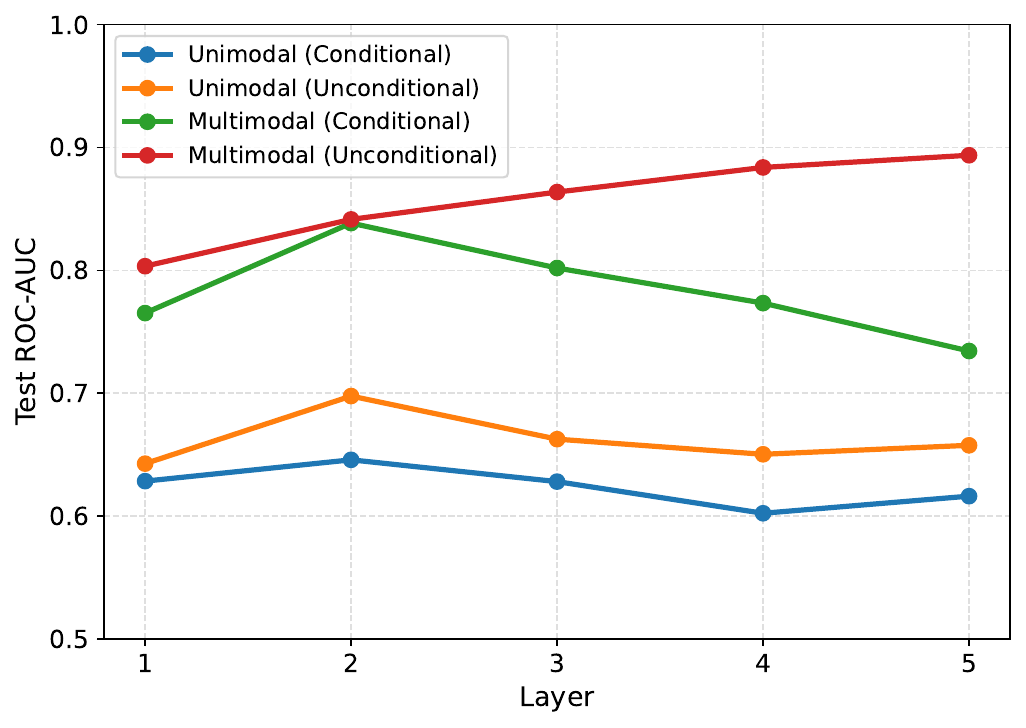} &
        \includegraphics[width=0.23\textwidth]{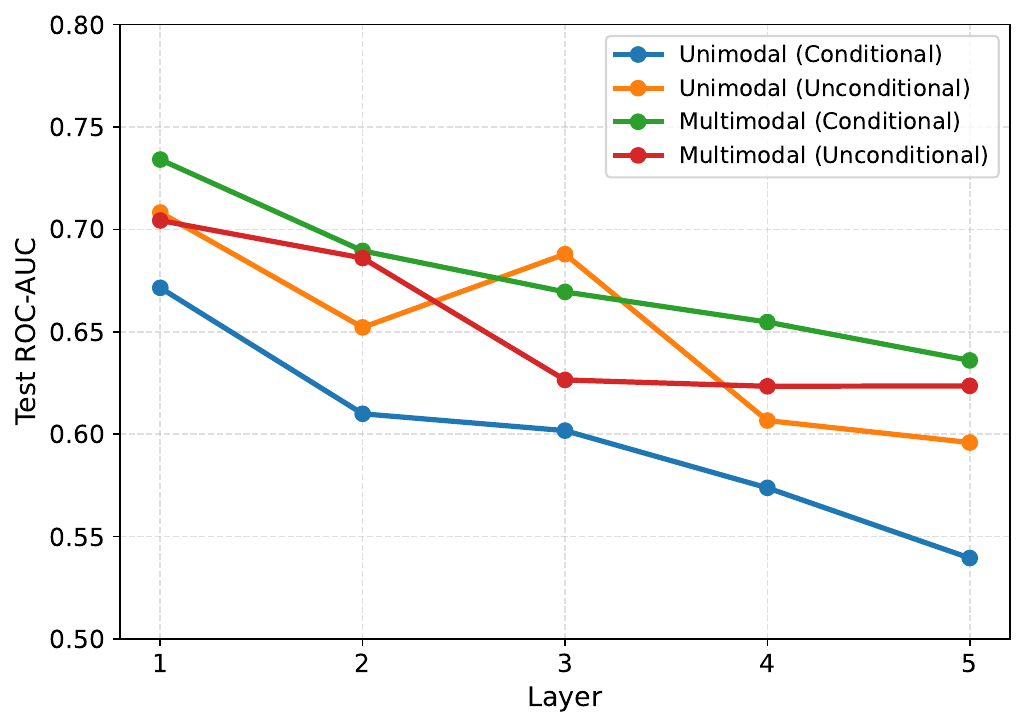} \\
        \vspace{-6pt}
        \small (a) Embeddings & \small (b) Attention weights\\
    \end{tabular}
    \vspace{-3pt}
    \caption{\small Comparison of ROC-AUC across layers using GATv2 embeddings and attention matrices encoder layers across four models}
    \vspace{-16pt}
    \label{fig:combined}
\end{figure}

\vspace{-24pt}
\subsection{Sex Discriminability with Fusion and Conditioning}
\vspace{-6pt}
Table.~\ref{tab:class} shows sex classification performance across true and reconstructed data, latent embeddings, and saliency maps under four model configurations, when using an independently trained SVM classifier. True fMRI achieved a consistent ROC-AUC of 0.78 across configurations, whereas reconstructed fMRI improved substantially with conditioning. For latent embeddings, the multimodal unconditional and conditional models achieved ROC-AUCs of 0.88 and 0.90, respectively, compared with 0.69 for unimodal unconditional, highlighting the contribution of cross-modal fusion. True sMRI was the most discriminative modality (ROC-AUC = 0.95 in both multimodal configurations). Reconstructed sMRI under multimodal conditioning achieved near-perfect classification. In contrast, saliency maps showed the weakest performance, with improvement in multimodal cases. Fig.~\ref{fig:combined} compares ROC-AUC across the five encoder layers using layer-wise embeddings and attention matrices. For embeddings, the multimodal unconditional model showed increasing discriminability from layer 1 to 5 (0.80 to 0.89), whereas the multimodal conditional model declined after layer 2, possibly due to injection of sex information at the latent and decoder input stages, reducing the need of progressive encoding of sex-related information and increasing entanglement and prior regularization in deeper embeddings. 
\vspace{-9pt}
\begin{table}[ht]
\centering
\vspace{-6pt}
\caption{\small Classification performance across fusion and conditioning}
\vspace{-6pt}
\begin{adjustbox}{max width=\linewidth}
\label{tab:class}
\begin{tabular}{|l|l|c|c|c|c|}
\hline
\textbf{Modality} & \textbf{Representation} & \textbf{ROC-AUC} & \textbf{Accuracy} & \textbf{Precision} & \textbf{Recall} \\ 
\hline
\multirow{4}{*}{\parbox{2cm}{Unimodal \\ Unconditional}}
& True Data (fMRI) & 0.78 & 0.72 & 0.75 & 0.62 \\ \cline{2-6}
& Recon Data (fMRI) & 0.68 & 0.68 & 0.74 & 0.50 \\ \cline{2-6}
& Latent Data & 0.69 & 0.64 & 0.63 & 0.61 \\ \cline{2-6}
& Saliency Weights & 0.57 & 0.52 & 0.00 & 0.00 \\ 
\hline
\multirow{6}{*}{\parbox{2cm}{Multimodal \\ Unconditional}}
& True Data (fMRI) & 0.78 & 0.72 & 0.75 & 0.62 \\ \cline{2-6}
& Recon Data (fMRI) & 0.77 & 0.70 & 0.76 & 0.55 \\ \cline{2-6}
& Latent Data & 0.88 & 0.78 & 0.81 & 0.71 \\ \cline{2-6}
& Saliency Weights & 0.69 & 0.59 & 0.88 & 0.16 \\ \cline{2-6}
& True Data (sMRI) & 0.95 & 0.89 & 0.89 & 0.86 \\ \cline{2-6}
& Recon Data (sMRI) & 0.89 & 0.78 & 0.80 & 0.72 \\ 
\hline
\multirow{4}{*}{\parbox{2cm}{Unimodal \\ Conditional}}
& True Data (fMRI) & 0.78 & 0.72 & 0.75 & 0.62 \\ \cline{2-6}
& Recon Data (fMRI) & 0.90 & 0.80 & 0.87 & 0.69 \\ \cline{2-6}
& Latent Data & 0.89 & 0.80 & 0.82 & 0.75 \\ \cline{2-6}
& Saliency Weights & 0.64 & 0.61 & 0.66 & 0.40 \\ 
\hline
\multirow{6}{*}{\parbox{2cm}{Multimodal \\ Conditional}}
& True Data (fMRI) & 0.78 & 0.72 & 0.75 & 0.62 \\ \cline{2-6}
& Recon Data (fMRI) & 0.92 & 0.80 & 0.85 & 0.71 \\ \cline{2-6}
& Latent Data & 0.90 & 0.82 & 0.83 & 0.79 \\ \cline{2-6}
& Saliency Weights & 0.76 & 0.66 & 0.69 & 0.53 \\ \cline{2-6}
& True Data (sMRI) & 0.95 & 0.89 & 0.89 & 0.86 \\ \cline{2-6}
& Recon Data (sMRI) & 1.00 & 0.99 & 1.00 & 0.98 \\ 
\hline
\end{tabular}
\vspace{-16pt}
\end{adjustbox}
\end{table}
\vspace{-9pt}

Attention weight discriminability declines monotonically from layers 1 to 5 across all configurations, consistent with the group difference analysis. Early layers capture heterogeneous sex-related connectivity contrasts, whereas deeper layers progressively transform these patterns into higher-order representations that are less directly decodable from attention coefficients. The multimodal conditional model generally achieved the highest attention-based discriminability, except at layer 3, where unimodal unconditional performed best. 
\vspace{-20pt}

\section{Conclusion}
\vspace{-9pt}
We propose a graph attention-based variational framework for jointly modeling functional and structural neuroimaging data from a large cohort. By integrating sFNC and GMV features within a unified graph representation, the model captured complex brain relationships while preserving biologically meaningful patterns. Experimental results demonstrated strong reconstruction performance across both modalities, while multimodal fusion and sex conditioning improved latent discriminability and stabilized structural reconstruction. Conditional models further amplified sex differences and achieved higher classification performance in reconstructed and latent representations. Analysis of encoder attention maps revealed meaningful layer-wise progression of sex-discriminative patterns. Overall, the proposed approach demonstrates the effectiveness of combining graph attention, multimodal fusion, and conditional generative modeling for neuroimaging-based biomarker discovery.
\vspace{-9pt}
\section{\small Acknowledgements}
\vspace{-9pt}
\small The work in this manuscript was supported by NIH grant R01EB006841. 
\vspace{-16pt}
\bibliographystyle{IEEEbib}
\bibliography{refs}

\end{document}